\documentclass[letterpaper]{article} 
\usepackage{aaai2027}  
\usepackage[hyphens]{url}  
\usepackage{graphicx} 
\usepackage{natbib}  
\usepackage{caption} 
\usepackage{algorithm}
\usepackage{algorithmic}

\usepackage{newfloat}
\usepackage{listings}
\DeclareCaptionStyle{ruled}{labelfont=normalfont,labelsep=colon,strut=off} 
\floatstyle{ruled}
\newfloat{listing}{tb}{lst}{}
\floatname{listing}{Listing}

\usepackage{booktabs}

\usepackage{amsmath}
\usepackage{multirow}

\title{PaperContract: Coordinated Paper-to-Video Generation and Localized Revision via a Persistent State}

\author{
    Jingqi Wu\textsuperscript{\rm 1,2}, Zheng Li\textsuperscript{\rm 3}, Xiang Li\textsuperscript{\rm 4,5}, Ming-Ming Cheng\textsuperscript{\rm 4,5}\corresponding,\\ 
    Shikun Feng\textsuperscript{\rm 2,6}\corresponding, Shiqi Yu\textsuperscript{\rm 1}\corresponding, Qinghe Huang\textsuperscript{\rm 7}
}
\affiliations{
    \textsuperscript{\rm 1}Department of Computer Science and Engineering, Southern University of Science and
Technology\\
\textsuperscript{\rm 2}Zhongguancun Academy, Beijing, China \\
\textsuperscript{\rm 3}Li Auto Inc. \\
\textsuperscript{\rm 4}VCIP, CS, Nankai University \\
\textsuperscript{\rm 5}NKIARI, Shenzhen Futian\\
\textsuperscript{\rm 6}Zhongguancun Institute of Artificial Intelligence, Beijing, China \\
\textsuperscript{\rm 7}College of Foreign Languages, Fujian Normal University\\
 cmm@nankai.edu.cn, fengshikun@zgci.ac.cn, yusq@sustech.edu.cn
}
\begin{document}

\maketitle

\begin{abstract}
Converting research papers into presentation videos requires
narration, slides, cursor motion, and talking-head composition
to remain aligned both semantically and temporally.  Existing pipelines decompose the task into loosely coupled stages, forcing each module to re-derive content from the paper or upstream outputs. We identify this \emph{semantic re-derivation problem} as the root cause of two recurring failures: cross-modal drift during generation, and full-pipeline reruns for even localized edits. We present \textbf{PaperContract}, which maintains a persistent, machine-readable contract state throughout generation and revision. The contract organizes each paper into ordered presentation units with narration, on-slide text, visual references, and downstream dependencies. It is then extended with word-level timing records to synchronize subtitles, cursor motion, and talking-head composition.
User instructions are translated into contract updates, and structural differencing identifies only the affected assets for regeneration. On the Paper2Video benchmark, PaperContract reaches a 43.0\% PresentArena win rate against author-recorded videos and 72.5\% IP Memory accuracy, while a localized revision round consumes roughly 29\% of the tokens, 47\% of the wall-clock time, and 21\% of the API cost of a full regeneration. \end{abstract}
\begin{links}
\link{Code}{https://github.com/bjzgcai/PaperContract}
\end{links}

\begin{figure}[t!]
\centering
\includegraphics[width=0.46\textwidth]{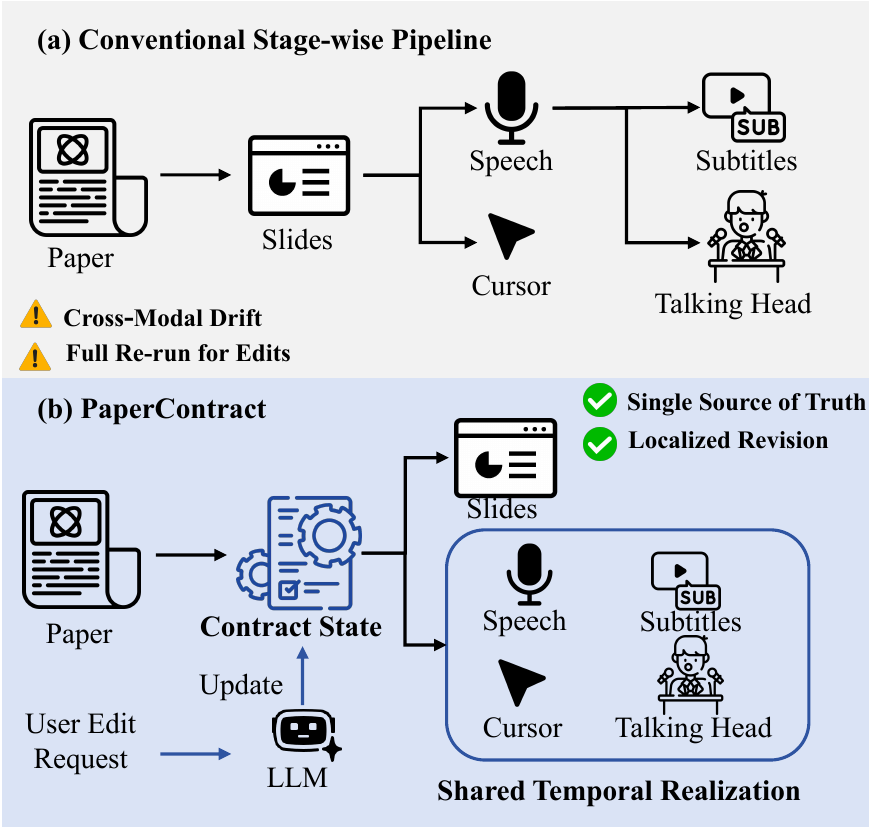}
\caption{
Comparison between conventional stage-wise paper-to-video pipelines and PaperContract.
\textbf{(a)} Existing pipelines decompose generation into loosely coupled stages. 
\textbf{(b)} PaperContract uses a persistent contract as the shared semantic state for all downstream modules, supporting coordinated generation and dependency-aware localized revision. 
}
\label{fig:idea}
\end{figure}
\section{Introduction}

Scientific communication increasingly incorporates multimodal formats such as presentation videos, which combine visual structure and spoken explanation to convey complex ideas. Automatically generating such videos from research papers~\cite{han2026mpresenter,Liu_2025_ICCV,shi-etal-2025-presentagent,zheng2026deeppresenterenvironmentgroundedreflectionagentic,xiao2026researchstudioreel} has potential applications in education, dissemination, and accessibility~\cite{ai4research}.

Existing paper-to-video systems~\cite{zhu2025paper2video,shi-etal-2025-presentagent,zheng2026deeppresenterenvironmentgroundedreflectionagentic} commonly decompose generation into slide synthesis~\cite{zheng2025pptagent,Ge_2025_CVPR,liang2025slidegencollaborativemultimodalagents}, speech synthesis~\cite{chen2025f5}, subtitle alignment~\cite{bain2023whisperx}, cursor grounding~\cite{qin2025ui,lin2025showui}, and talking-head rendering~\cite{li2025ditto,cui2024hallo2}. Recent agentic pipelines improve initial generation through key-scene planning, as in Preacher~\cite{Liu_2025_ICCV}, or through specialized agents for planning, reviewing, and layout design, as in mPresenter~\cite{han2026mpresenter}. ResearchStudio-Reel~\cite{xiao2026researchstudioreel}, while primarily focused on poster generation, further maintains a shared asset bundle with stable identifiers and claim anchors. However, these structures mainly guide generation or organize source materials rather than preserve the realized dependencies among slides, narration, and temporal composition. As a result, a localized edit, such as shortening the methodology section, still requires the system to reconstruct the affected cross-modal relationships or rerun downstream components, introducing unnecessary computation and potential semantic drift.

We refer to this failure mode as the \emph{semantic re-derivation problem}. Beyond making revision costly, it also undermines generation-time consistency: since no shared record constrains modalities to agree, narration may mention content absent from the slide, subtitles may drift from the spoken track, or cursor movements may highlight unrelated regions.

We propose \textbf{PaperContract}, a contract-centered framework that treats the intermediate representation as a persistent, machine-readable system state for paper-to-video generation and revision, as shown in Fig.~\ref{fig:idea}\textbf{(b)}. The contract explicitly specifies per-slide narration, visible text, visual assets, and dependency information; it is constructed once from the paper and consumed by all downstream modules as the authoritative semantic source. PaperContract operationalizes this in two ways. During generation, slides are rendered from contract fields and repaired through QA-guided refinement; narration is synthesized once per slide, and word-level forced-alignment timestamps are lifted into shared temporal records that directly drives subtitles, cursor motion, and talking-head composition. During revision, a natural-language edit is mapped to a contract update; PaperContract computes a structural diff and selectively invalidates only the affected slides, audio clips, animations, and timeline-dependent assets, reusing unchanged assets from cache.

\paragraph{Contributions.}
\begin{itemize}
\item Problem identification and reframing. We identify the \emph{semantic re-derivation problem} as a common source of both cross-modal drift during generation and full-pipeline reruns during revision in stage-wise and agent-based paper-to-video systems. We reframe generation and editing as operations over a persistent, machine-readable state rather than a transient plan discarded after generation.

\item Contract-driven multimodal realization. We coordinate slide rendering, narration, subtitles, cursor motion, and talking-head composition through a shared contract state. 

\item Dependency-aware localized revision. We translate natural-language edits into contract updates, verify them through deterministic structural differencing over persistent identifiers, and invalidate only the downstream dependency closure of the changed fields. This enables unchanged slides, audio, alignment records, and talking-head clips to be reused from cache.

\item Empirical validation. On Paper2Video~\cite{zhu2025paper2video}, PaperContract reaches 43.0\% PresentArena win rate and 72.5\% IP Memory over the evaluated baselines. As a proof of concept for the revision mechanism, one round of edits derived from PresentQuiz failures recovers those items in-distribution (detail/understanding 0.866/0.960$\rightarrow$0.926/0.976) at roughly 29\% tokens, 47\% time, and 21\% cost of a full run.
\end{itemize}

\section{Related Work}

\subsection{Scientific Presentation Generation}
Scientific presentation generation spans document-to-slide and paper-to-video systems. Document-to-slide methods typically combine content selection, hierarchical organization, layout planning, and iterative visual refinement~\cite{sun-etal-2021-d2s,Fu2021DOC2PPTAP,zheng2025pptagent,Ge_2025_CVPR}. Paper-to-video systems further introduce narration, subtitles, presenter animation, and temporal composition to transform static slides into synchronized presentation videos~\cite{shi-etal-2025-presentagent,zhu2025paper2video}. More recent agentic approaches improve the initial generation process through key-scene planning, as in Preacher~\cite{Liu_2025_ICCV}, or through specialized agents for content planning, review, and layout design, as in mPresenter~\cite{han2026mpresenter}. ResearchStudio-Reel~\cite{xiao2026researchstudioreel} additionally organizes reusable source assets using stable identifiers and claim-level anchors.

These methods substantially improve content organization and visual realization, but their structured representations mainly guide generation or manage source materials. They generally do not preserve the realized relationships among slide content, narration, timing, and downstream media after the final video has been produced. Consequently, later edits may require affected cross-modal relationships to be reconstructed or downstream modules to be rerun. PaperContract instead retains slide-level semantics, temporal anchors, and cross-asset dependencies as persistent state, enabling both coordinated multimodal realization and localized regeneration in response to post-generation edits.

\subsection{Structured Representations and Persistent System State}
Structured intermediate representations are widely used to improve reliability in complex generation and reasoning systems. Program sketches and executable plans constrain model outputs with explicit structures~\cite{austin2021program,Wang2024TroVEIV}, while inter-agent protocols coordinate roles, messages, and intermediate results in multi-agent workflows~\cite{hong2024metagpt,camel}. Stateful inference-time search further demonstrates that retaining structured feedback and intermediate states across iterations can reduce redundant reasoning and support more consistent refinement~\cite{lalan2025multi}.

PaperContract applies this principle to multimodal presentation generation, but differs from transient plans that are discarded once generation is complete. Its contract remains explicit and machine-readable throughout both generation and revision, recording semantic fields, shared temporal records, stable asset identifiers, and their dependencies. When an edit changes part of the contract, structural differencing identifies the affected fields and propagates invalidation only through their downstream dependency closure. Unchanged slides, narration, alignment records, and visual assets can therefore be reused rather than regenerated, making revision more traceable and computationally efficient.
\begin{figure*}[!t]
\centering
\includegraphics[width=0.98\textwidth]{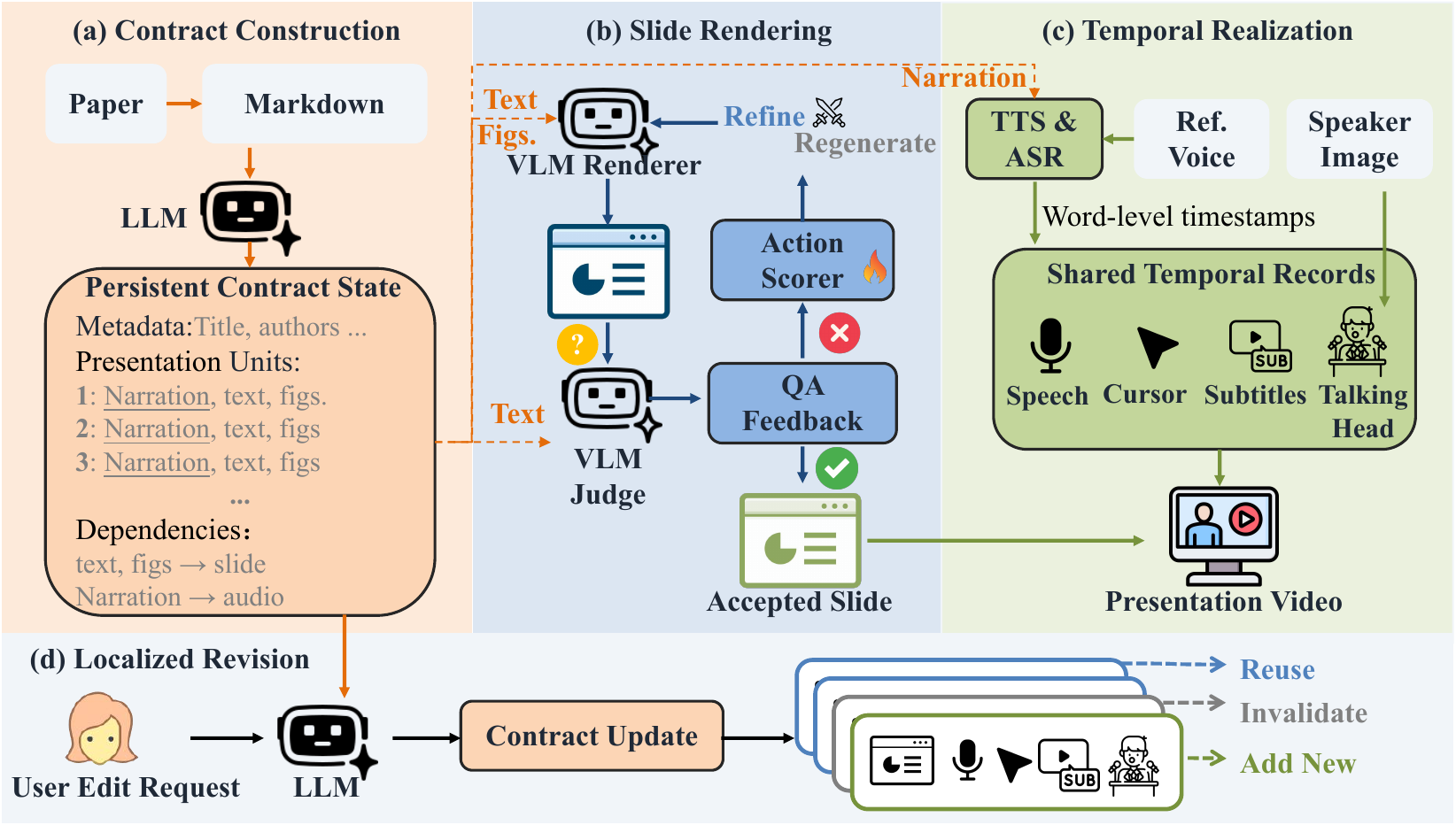}
\caption{
Overview of PaperContract.
\textbf{(a) Contract Construction:} The input paper is converted into Markdown and organized by an LLM into a persistent contract containing document metadata and ordered presentation units.
\textbf{(b) Contract-Constrained Slide Rendering:} Contract fields are rendered into slides through a bounded QA loop that iteratively renders, evaluates, and refines each slide.
\textbf{(c) Contract-Driven Temporal Realization:} Narration audio is synthesized and aligned to produce shared temporal records for subtitles, cursor motion, and talking-head composition.
\textbf{(d) Contract-Guided Localized Revision:} User instructions are translated into contract updates, enabling unaffected assets to be reused and only affected assets to be regenerated.}
\label{fig:method}
\end{figure*}

\section{Method}
\label{sec:method}

\textbf{Overview.}
We propose PaperContract, a contract-centered framework for paper-to-video generation and revision. 
As shown in Fig.~\ref{fig:method}, PaperContract maintains a persistent, machine-readable \emph{contract state}, rather than a transient plan discarded after generation. 
This state records per-slide narration, visible text, visual assets, and downstream dependencies, and is consumed by downstream modules as the shared semantic source for multimodal realization. 
Because the state persists after generation, post-generation edits can be localized to affected semantic units, while unchanged assets are reused from cache.

Given a paper $\mathcal{D}$, a speaker image $\mathcal{I}$, and a reference voice $\mathcal{A}$, PaperContract operates in four stages:
\textbf{(1)~Contract Construction}  parses $\mathcal{D}$ into a Markdown intermediate and prompts an LLM to emit the contract state $\mathcal{C}$, which encodes paper metadata and per-slide presentation units.
\textbf{(2)~Contract-Constrained Slide Rendering} expands each slide unit into a layout-ready specification and uses QA-guided refinement to repair missing, extraneous, or poorly formatted slide content.
\textbf{(3)~Contract-Driven Temporal Realization}  synthesizes narration audio and runs a single forced-alignment pass to produce a shared word-level timing reference for subtitles, cursor animation, and talking-head composition.
\textbf{(4)~Contract-Guided Localized Revision} maps user edits onto $\mathcal{C}$ and propagates them through structural diffing and selective invalidation, so unchanged units reuse cached artifacts.

\subsection{Contract Construction}
\label{sec:contract_construction}
Given an input paper $\mathcal{D}$, we construct a persistent contract state $\mathcal{C}$ that organizes the paper into an ordered sequence of presentation units and explicitly records their downstream dependencies. We first convert the rendered PDF into a Markdown representation containing the paper text, section structure, and extracted figure paths.

An LLM then generates an ordered sequence of presentation units,
\begin{equation}
\mathcal{U}=(c_1,\ldots,c_N),
\end{equation}
where each unit is defined as
\begin{equation}
c_i =
\bigl(
\mathrm{id}_i,
\mathbf{z}_i^{\mathrm{nar}},
\mathbf{z}_i^{\mathrm{text}},
\mathbf{z}_i^{\mathrm{fig}}
\bigr).
\end{equation}
Here, $\mathrm{id}_i$ is a persistent identifier that remains unchanged under slide reordering, while $\mathbf{z}_i^{\mathrm{nar}}$, $\mathbf{z}_i^{\mathrm{text}}$, and $\mathbf{z}_i^{\mathrm{fig}}$ denote the narration script, on-slide text, and referenced figures, respectively. Each figure reference links an extracted figure asset to the presentation unit in which it is used.

The full contract is defined as
\begin{equation}
\mathcal{C}=(\mathcal{M},\mathcal{U},G), \qquad G=(V,E),
\end{equation}
where $\mathcal{M}$ contains document metadata and $G$ is a dependency graph. Each vertex $v\in V$ represents either a contract field or a downstream asset generated from it, while each edge $(u,v)\in E$ represents a dependency from $u$ to $v$.

Dependencies are recorded at the field level. Let $F=\{\mathrm{nar},\mathrm{text},\mathrm{fig}\}$ and let $v_{d,f}\in V$ denote the field node with persistent unit identifier $d$ and field type $f\in F$, whose value is $\mathbf{z}_{d}^{f}$.
For example,
\begin{equation}
{
v_{\mathrm{id}_i,\mathrm{text}},
v_{\mathrm{id}_i,\mathrm{fig}}}
\rightarrow a_i^{\mathrm{slide}},
\qquad
v_{\mathrm{id}_i,\mathrm{nar}}
\rightarrow a_i^{\mathrm{audio}},
\end{equation}
where $a_i^{\mathrm{slide}}$ and $a_i^{\mathrm{audio}}$ denote the slide and audio assets. 

The resulting contract provides a shared state for downstream modules and enables local revisions to update only the affected assets.

\subsection{Contract-Constrained Slide Rendering}
\label{sec:slide_rendering}

For each presentation unit $c_i$, we render the corresponding slide image as
\begin{equation}
x_i=\mathrm{VLM}\left(
\mathbf{z}_i^{\mathrm{text}},
\mathbf{z}_i^{\mathrm{fig}},
\mathcal{T}
\right),
\end{equation}
where $\mathcal{T}$ denotes the layout template. The referenced figures in $\mathbf{z}_i^{\mathrm{fig}}$ and the institution logo are incorporated into the rendered slide.

\textbf{QA-Guided Refinement.}
To ensure that each rendered slide faithfully realizes the contract, we wrap slide generation in a bounded multi-attempt QA loop. This step checks whether the slide preserves the contract-specified on-slide text and figures while avoiding omitted content, extraneous elements, and layout violations, as illustrated in Fig.~\ref{fig:refined_vi_result}.

Each attempt $r$ is reviewed by a VLM judge $q_{i,r}=\mathrm{J}(x_{i,r}, \mathbf{z}_i^{\text{text}},\mathcal{T})$ that returns content/style scores $(s^c_{i,r},s^s_{i,r})$ together with structured feedback on content, style, layout, and text gaps. We retain the best attempt $\hat{r}_i$ based on balanced content and style scores, using the average score and attempt index as tie-breakers.

If $\hat{r}_i$ has not passed the rubric thresholds $\tau^c$ and $\tau^s$, we route the judge feedback to a learned action scorer that decides how to allocate the next attempt. \textsc{Refine} re-conditions the VLM on the current image and feedback, whereas \textsc{Regenerate} redraws a fresh sample from the VLM conditioned only on $(\mathbf{z}_i^{\text{text}}, \mathbf{z}_i^{\text{fig}}, \mathcal{T})$ without prior-attempt context. Since neither action dominates a priori, we treat this choice as a contextual bandit and score each action $u$ by
\begin{equation}
\mathrm{score}(u)=b_u+w_u^\top \phi(q_{i,\hat{r}_i}),
\end{equation}
where $\phi$ encodes the four feedback gaps into a context vector. We execute the higher-scoring action and update its parameters with reward
\begin{equation}
\rho=\tfrac{1}{2}\bigl((s^c-\tau^c)/\tau^c+(s^s-\tau^s)/\tau^s\bigr)
\end{equation}
via clipped gradient steps:
\begin{equation}
\begin{aligned}
    w_u \leftarrow w_u + \eta\,\rho\,\phi, \quad
    b_u \leftarrow b_u + \eta\,\rho.
\end{aligned}
\end{equation}
The judge scores candidate slides for acceptance, while the action scorer decides whether remaining attempts should refine or regenerate. Search terminates once both thresholds are met or the retry budget is exhausted, at which point we accept the best-so-far candidate as $x_i^\star$.

\subsection{Contract-Driven Temporal Realization}
\label{sec:temporal}

To extend the contract from semantic content to temporal realization, we derive per-slide temporal records $\mathcal{V}=(\mathcal{V}_1,\ldots,\mathcal{V}_N)$ from a single forced-alignment pass. These records are stored in the contract and provide a shared timing reference for subtitles, cursor motion, and talking-head composition.

\textbf{Speech synthesis and alignment.}
For each presentation unit $c_i$, we synthesize its narration audio as
\begin{equation}
a_i = \mathrm{TTS}(\mathbf{z}_i^{\text{nar}},\mathcal{A}),
\end{equation}
where $\mathcal{A}$ denotes the speaker reference.  Forced alignment then produces a word-level timing record
\begin{equation}
    \mathcal{V}_i = \mathrm{Align}(a_i,\;\mathbf{z}_i^{\text{nar}}) = \{(w_{i,j},\;t^{s}_{i,j},\;t^{e}_{i,j})\}_{j=1}^{m_i},
\end{equation}
where $w_{i,j}$ is the $j$-th word in the narration of presentation unit $c_i$, $t^{s}_{i,j}$ and $t^{e}_{i,j}$ denote its start and end times, and $m_i$ is the total number of aligned words.
We lift these local timestamps onto a global timeline via the cumulative offset $\Delta_i = \sum_{k=1}^{i-1}\mathrm{dur}(a_k)$:
\begin{equation}
    \hat{t}^{s}_{i,j} = t^{s}_{i,j} + \Delta_i, \qquad
    \hat{t}^{e}_{i,j} = t^{e}_{i,j} + \Delta_i,
\end{equation}
so subtitles are globally synchronized without a second alignment pass.

\textbf{Cursor and talking-head.}
The same temporal records drive the remaining visual channels. For cursor animation, we segment the narration into half-sentence units $\{g_{i,k}\}$ and ground each unit on the rendered slide via UI-TARS~\cite{qin2025ui}:
\[
p_{i,k}=\mathrm{Ground}(x_i^\star, g_{i,k}).
\]
The cursor moves to $p_{i,k}$ over the aligned interval $[\hat{t}^{s}_{i,\ell_k}, \hat{t}^{e}_{i,r_k}]$. We synthesize talking-head clips as $h_i = \mathrm{M}(\mathcal{I}, a_i)$ using Ditto~\cite{li2025ditto} and composite them in a picture-in-picture layout. 

\subsection{Contract-Guided Localized Revision}
\label{sec:revision}
By maintaining an explicit and persistent contract, PaperContract avoids the bottleneck of full-pipeline regeneration. Natural-language edits (e.g., add a comparison slide'' or shorten the methodology section'') are resolved directly within $\mathcal{C}$ , propagating only minimal, targeted updates to downstream assets.

\textbf{Contract update.}
Given the current contract $\mathcal{C}$ and a user request, an LLM produces an updated contract $\widetilde{\mathcal{C}}$ and an edit plan $\Pi$ specifying the affected fields and operations, such as addition, modification, or deletion. 

\textbf{Structural diff.}
Let the original and revised contracts be denoted by
$\mathcal{C}=(\mathcal{M},\mathcal{U},G)$ and
$\widetilde{\mathcal{C}}=(\widetilde{\mathcal{M}},
\widetilde{\mathcal{U}},\widetilde{G})$,
with corresponding identifier sets
$I=\{\mathrm{id}_i\mid c_i\in\mathcal{U}\}$ and
$\widetilde{I}=\{\widetilde{\mathrm{id}}_i
\mid \widetilde{c}_i\in\widetilde{\mathcal{U}}\}$. For each field $f\in F$, define $\sigma_f(d)=\mathrm{Hash}(\mathbf{z}_{d}^{f})$ and $\widetilde{\sigma}_f(d)=\mathrm{Hash}(\widetilde{\mathbf{z}}_{d}^{f})$. The deterministic diff retains field identities:
\begin{equation}
\begin{aligned}
I^{+} &= \widetilde{I}\setminus I, \quad
I^{-} = I\setminus\widetilde{I}, \\
D^{\Delta} &= \{(d,f)\in (I\cap\widetilde{I})\times F \mid  \sigma_f(d)\neq\widetilde{\sigma}_f(d)\}, \\
D^{-} &= D^{\Delta}\cup(I^{-}\times F), \quad
D^{+} = D^{\Delta}\cup(I^{+}\times F).
\end{aligned}
\end{equation}
Here, $D^{\Delta}$ identifies modified fields in surviving units, while $D^{-}$ and $D^{+}$ also include all fields of deleted and inserted units, respectively. We separately compare the ordered identifier sequences: insertion, deletion, or reordering updates an order field node feeding the global timeline, preserving unchanged per-unit assets. Changes to other contract inputs, such as document metadata, are likewise seeded at their own field nodes.

\textbf{Selective invalidation.}
We invalidate stale assets in the old graph and materialize changed assets in the revised graph. For per-unit edits, let $B^{-}=\{v_{d,f}\mid(d,f)\in D^{-}\}\subseteq V$ and $B^{+}=\{\widetilde{v}_{d,f}\mid(d,f)\in D^{+}\}\subseteq\widetilde{V}$ be the old and revised field-node sets, respectively; changed order or metadata nodes are included when applicable. Let $V_{\mathrm{asset}}\subseteq V$ denote the generated-asset vertices. The stale assets are
\begin{equation}
\mathcal{A}^{-}=\mathrm{Reach}_{G}(B^{-})\cap V_{\mathrm{asset}},
\end{equation}
where $\mathrm{Reach}_{G}(B^{-})$ contains vertices reachable from $B^{-}$ through dependency edges. We update the fields in $B^{+}$ and materialize their required descendants according to $\widetilde{G}$. Each asset's cache key hashes its direct inputs and generation configuration; cached results are reused only when the key matches. Accordingly, text- or figure-only changes invalidate slide realizations and dependent cursor grounding, while preserving narration audio, alignment, and talking-head clips. Narration-only changes preserve slide images but invalidate audio, alignment, subtitles, narration-dependent cursor grounding and animations, and talking-head clips. Audio-duration changes further propagate through the global timeline to affected descendants. Since narration audio is keyed by script and speaker configuration rather than slide index, unchanged audio remains reusable after insertions shift slide positions. Insertions, deletions, and reorderings update the ordered-audio input, triggering recomputation of the global timeline and its descendants. The pipeline then resumes on $\widetilde{G}$ using the surviving cache as a memo table, executing only missing or invalidated nodes. 

\section{Experiments}
\label{sec:experiments}
\begin{table*}[!tbhp]
  \centering
\setlength{\tabcolsep}{5pt}{
  \begin{tabular*}{\linewidth}{l c c c c c c c}
    \toprule
    \multirow{2}{*}{Method} &
    \multicolumn{2}{c}{Similarity$\uparrow$} &
    \multirow{2}{*}{Arena$\uparrow$} &
    \multicolumn{2}{c}{PresentQuiz Acc.$\uparrow$} &
    \multirow{2}{*}{IP Memory$\uparrow$} &
    \multirow{2}{*}{Avg. Dur.(s)}\\
    \cmidrule(lr){2-3}\cmidrule(lr){5-6}
    & Speech & Content & & Detail & Understand.\\
    \midrule
    HumanMade & \textbf{1.00} & \textbf{5.00}  & \textbf{50.0\%}  & 0.738  & 0.908  & - & 375.15\\
    \midrule
    Wan2.2~\cite{wan} & NA & NA & 1.1\% & 0.251 & 0.551 & 11.5\% & 4.00\\
    Veo3~\cite{deepmind2025veo3} & 0.133 & NA & 1.2\% & 0.367 & 0.585 & 31.3\% & 8.00\\
    PresentAgent\textsubscript{GPT4.1}~\cite{shi-etal-2025-presentagent} & 0.045 & 1.47 & 2.0\% & 0.548 & 0.654 & 12.5\% & 430.20\\
    PaperTalk\textsubscript{GPT4.1}~\cite{zhu2025paper2video} & 0.646 & 1.97 & 17.0\% & 0.842  & 0.951 & \underline{50.0\%} & 234.36\\
    \midrule
    \textbf{PaperContract}\textsubscript{Qwen2.5+Python-ppt}& 0.727 & 1.63 &-&-&-&-&137.25\\
    \textbf{PaperContract}\textsubscript{GPT4.1+Python-ppt}&0.722&\underline{2.31}&42.0\%&0.864&\underline{0.960}&-&239.48\\
    \textbf{PaperContract}\textsubscript{GPT4.1+Gemini Flash}
    & 0.722 & 2.22 & \underline{43.0}\% & \underline{0.866} & \underline{0.960} & \textbf{72.5}\% & 239.48\\
    \textbf{$+$ Localized Revision}&\underline{0.729}&-&-&\textbf{0.926}&\textbf{0.976}&-&286.91\\
    \bottomrule
  \end{tabular*}}
  \caption{
\textbf{Detailed evaluation results on the Paper2Video benchmark.}
Bold and underline indicate the best and second-best results.
``Speech'' and ``Content'' denote speech/content similarity.
``Arena'' denotes PresentArena win rate.
``Detail'' and ``Understanding'' denote PresentQuiz accuracy on detail-level and understanding-level questions.
NA means the method is not applicable to the metric, and ``-'' indicates that the metric is not evaluated for this variant.
}
\label{tab:main_result}
\end{table*}

\begin{table*}[!t]  
\centering  
\setlength{\tabcolsep}{5pt}{  
\begin{tabular*}{\linewidth}{l c c c c c c c c c c}    
\toprule    
\multirow{2}{*}{Variant} &    
\multicolumn{2}{c}{Similarity$\uparrow$} &     
\multicolumn{2}{c}{PresentQuiz Acc.$\uparrow$} &     
\multirow{2}{*}{Tokens (K) $\downarrow$}  & \multirow{2}{*}{Time (min.)$\downarrow$} & \multirow{2}{*}{Cost (\text{\$})$\downarrow$} & \multirow{2}{*}{Avg. Dur.(s)} \\    
\cmidrule(lr){2-3}\cmidrule(lr){4-5}    
& Speech & Content &  Detail & Understand. \\    
\midrule    
w/o Contract          & 0.713 & 1.88 & 0.859 & 0.952 &85&26.2& 1.375& 281.21\\       
\textbf{PaperContract}           & \textbf{0.722} & \textbf{2.22} & \textbf{0.866} & \textbf{0.960} &\textbf{84}&\textbf{18.3}&\textbf{1.333}& 239.48 \\    
\bottomrule  
\end{tabular*}  
}  
\caption{\textbf{Controlled contract ablation.}
  ``w/o Contract'' prompts downstream stages directly with raw text and upstream outputs instead of contract fields to isolate the contract state's effect.
  }
  \label{tab:contract_ablation}
\end{table*}

\subsection{Setup}

\textbf{Implementation Details.} We use \textit{GPT-4.1}~\cite{openai2025gpt41} for contract construction and localized revision, and \textit{Gemini-3.1-Flash-Image-Preview}~\cite{googledeepmind2026gemini31flashimage} as the VLM renderer and judge. A fully open-source variant replaces the contract LLM with \textit{Qwen2.5}~\cite{qwen2.5} and uses a Python-ppt renderer. QA-guided refinement uses thresholds $\tau^c=10$, $\tau^s=8$, and bandit learning rate 0.08. Narration is synthesized once per slide, then a single forced-alignment pass~\cite{bain2023whisperx} produces the word-level timestamps shared by subtitles, cursor grounding (UI-TARS~\cite{qin2025ui}), and talking-head synthesis (Ditto~\cite{li2025ditto}). Local modules run on two NVIDIA A100-80GB GPUs.

\textbf{Baselines.} We compare against \textbf{(i)} \emph{end-to-end video generators}~\cite{wan,deepmind2025veo3} and \textbf{(ii)} \emph{multi-agent frameworks}~\cite{shi-etal-2025-presentagent,zheng2025pptagent,zhu2025paper2video} that assemble slides, narration, and assets in separate stages.

\textbf{Benchmark and metrics.} We evaluate on Paper2Video~\cite{zhu2025paper2video}, which pairs 100 peer-reviewed conference papers with author-recorded videos.\footnote{We exclude one tutorial paper (``All Things ViTs'') that does not conform to the standard research paper format.} We report seven metrics: from Paper2Video, \textbf{Meta Similarity} (surface-level alignment), \textbf{PresentArena} (VideoLLM pairwise preference vs.\ human reference), \textbf{PresentQuiz} (content-conveyance QA), and \textbf{IP Memory} (author visibility and memorability); from PPTEval~\cite{zheng2025pptagent}, \textbf{Content}, \textbf{Design}, and \textbf{Coherence} scored by GPT-4.1.


\begin{table}[!htbp]
  \centering
  \setlength{\tabcolsep}{5pt}{
  \begin{tabular}{lccc}
    \toprule
    Method & Content  & Design  & Coherence \\
    \midrule
    HumanMade & \underline{4.43} & 2.85 & 2.73 \\
    \midrule
    $\text{PPTAgent}$ & 4.07 & 2.02 & 2.06 \\
    $\text{PaperTalk}$ & 4.34 & 2.85 & 3.84 \\
    \midrule
    \textbf{PaperContract}$_\text{Python-ppt}$ & 3.55 & 3.70 & \underline{4.15}\\
    \textbf{PaperContract}$_\text{Gemini Flash}^\star$ & \textbf{4.80} & \underline{4.71} & \textbf{4.91}\\
    \textbf{PaperContract}$_\text{Gemini Flash}$ & \textbf{4.80} & \textbf{4.74} & \textbf{4.91}\\
    \bottomrule
  \end{tabular}
  }
  \caption{\textbf{Evaluation result on slide quality.} $^\star$ represents a simple version without QA-Guided Refinement.}
  \label{tab:slide_quality}
\end{table}
\begin{table}[!htbp]
  \centering
  \begin{tabular}{lc}
    \toprule
    Method & Human Rating$\uparrow$ \\
    \midrule
    HumanMade & 3.81 \\
    PaperTalk & 3.84 \\
    \textbf{PaperContract} & \textbf{3.93} \\
    \bottomrule
  \end{tabular}
  \caption{\textbf{Blinded human evaluation.}
  Seven annotators rated videos from 30 sampled paper-video groups on a discrete 1--5 scale for overall presentation quality.
  }
  \label{tab:human_eval}
\end{table}

\begin{figure}[t]
  \centering
  \includegraphics[width=0.49\textwidth]{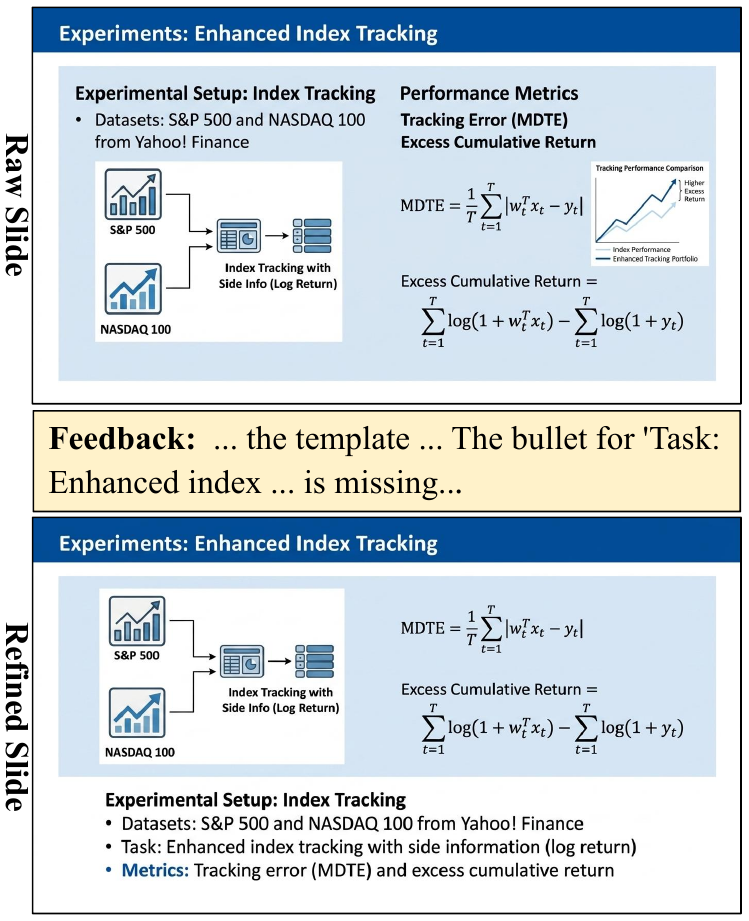}
  \caption{Slide visualization of QA-guided refinement. 
  }
  \label{fig:refined_vi_result}
\end{figure}
\begin{figure*}[!t]
  \centering
  \includegraphics[width=0.98\textwidth]{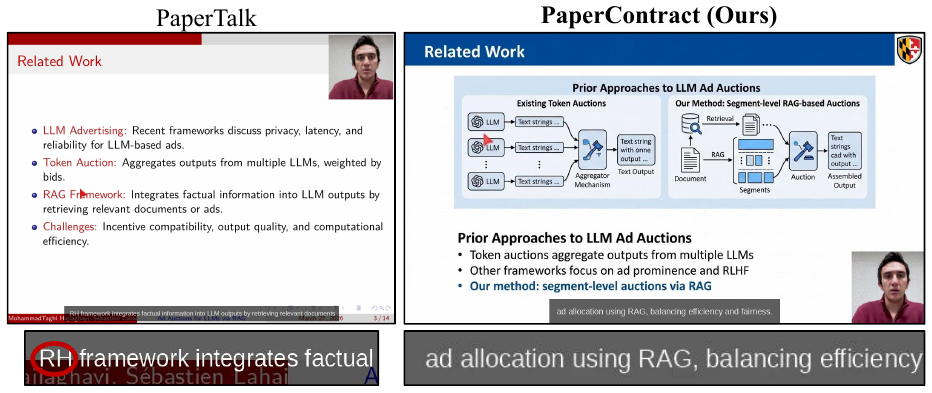}
  \caption{Qualitative comparison between PaperTalk~\cite{zhu2025paper2video} and PaperContract. 
  }
  \label{fig:result}
\end{figure*}
\subsection{Main Results}
Table~\ref{tab:main_result} reports the main results. PaperContract with Gemini Flash attains the highest PresentArena win rate (43.0\%), detail accuracy (0.866), and IP Memory (72.5\%) among machine-generated methods, and ties for the highest understanding accuracy (0.960). Compared with PaperTalk~\cite{zhu2025paper2video}, PresentArena rises from 17.0\% to 43.0\% and IP Memory from 50.0\% to 72.5\%. We further evaluate narration–visual consistency by matching video frames sampled at 20\%, 50\%, and 80\% of each video's duration with the corresponding ASR windows. PaperContract achieves a consistency score of 68.56\%, significantly outperforming human-made videos (57.80\%, $p=0.0062$).

The Python-ppt variant, which swaps in a constrained template renderer, obtains nearly identical speech similarity (0.722) and PresentQuiz accuracies (0.864/0.960), indicating that these content-related metrics are not contingent on the image-native renderer. Further replacing the contract LLM with open-source Qwen2.5~\cite{qwen2.5} yields comparable speech similarity (0.727), suggesting that the contract abstraction is not tied to a specific proprietary backbone. End-to-end generators (Wan2.2, Veo3) produce much shorter videos (4--8~s) with lower PresentQuiz scores, while multi-agent baselines retain more content but lag on PresentArena and IP Memory.

Table~\ref{tab:slide_quality} zooms in on the slide deck. PaperContract with Gemini Flash obtains the highest PPTEval scores on all three dimensions (4.80/4.74/4.91). The Python-ppt variant retains higher coherence than baselines (4.15) but lower content, consistent with a division of labor in which the contract supplies semantic specifications and the renderer determines visual realization quality.

Fig.~\ref{fig:result} gives a qualitative view on the same input paper. 

\paragraph{Human evaluation and uncertainty.}
Table~\ref{tab:human_eval} reports the blinded human evaluation: PaperContract obtains the highest mean rating (3.93), above PaperTalk (3.84) and HumanMade (3.81). 
Table~\ref{tab:uncertainty} lists 95\% bootstrap confidence intervals for the main metrics. 
The narrow intervals on PresentQuiz detail and understanding suggest stable per-paper accuracy.

\subsection{Ablation and Efficiency}

In the controlled contract ablation, all other modules are held fixed (Table~\ref{tab:contract_ablation}). Removing the contract reduces content similarity from 2.22 to 1.88 and PresentQuiz detail and understanding accuracy from 0.866/0.960 to 0.859/0.952, while increasing generation time from 18.3 to 26.2 minutes. 
These results suggest that shared contract fields help maintain semantic consistency across stages while reducing redundant semantic reconstruction.

With the contract fixed, the Python-ppt renderer maintains speech similarity and nearly preserves PresentQuiz accuracy, but yields lower slide content and design scores (Table~\ref{tab:slide_quality}). QA-guided refinement further improves the design score by 0.03, without affecting content or coherence, suggesting that it primarily corrects visual realization errors (Fig.~\ref{fig:refined_vi_result}).

Finally, removing shared temporal records (PaperContract$^\star$ in Table~\ref{table:cost}) increases generation time from 18.3 to 25.9 minutes, with comparable token consumption and API cost. Sharing a single forced-alignment pass reduces generation time by 29.3\%, highlighting the efficiency benefits of reusing intermediate temporal records.

\begin{table}[!t]
  \centering

  \setlength{\tabcolsep}{4pt}{
  \begin{tabular}{lccc}
    \toprule
    Method & Tokens (K)  & Time (min.) & Cost (\text{\$})\\
    \midrule
    Veo3 & NA & 0.4 & 1.667 \\
    Wan2.2 & NA & 8.1 & 0.280 \\
    PresentAgent & 241 & 39.5 & 0.003  \\
    PaperTalk & 62 & 48.1  & 0.001 \\
    \hline
    \textbf{PaperContract}$^\star$ & 84 & 25.9 & 1.333\\
    \textbf{PaperContract} & 84 & 18.3 & 1.333\\
    \textbf{Localized Revision} & 24 & 8.6 & 0.274\\
    \bottomrule
  \end{tabular}
  }
    \caption{\textbf{Generation cost.} $^\star$ denotes a simplified variant without the shared temporal records.}
  \label{table:cost}
\end{table}

\begin{table}[!t]
  \centering
    \setlength{\tabcolsep}{4pt}{
  \begin{tabular}{lc}
    \toprule
    Metric & Mean [95\% CI] \\
    \midrule
    Content Similarity & 2.220 [2.080, 2.350] \\
    Speech Similarity & 0.722 [0.704, 0.748] \\
    PresentArena & 0.430 [0.380, 0.480] \\
    PresentQuiz Detail & 0.866 [0.857, 0.876] \\
    PresentQuiz Understanding & 0.960 [0.955, 0.966] \\
    IP Memory & 0.725 [0.575, 0.850] \\
    \bottomrule
  \end{tabular}}
  \caption{Uncertainty estimates for PaperContract.
  }
  \label{tab:uncertainty}
\end{table}

\subsection{Localized Revision Analysis}

The last row of Table~\ref{tab:main_result} simulates one round of contract-guided revision by converting incorrectly answered PresentQuiz items into revision prompts and re-realizing only the assets affected by the structural diff. Detail accuracy rises from 0.866 to 0.926 and understanding from 0.960 to 0.976, with speech similarity nearly unchanged (0.729). Since prompts are derived from PresentQuiz failures, these scores reflect in-distribution recovery rather than held-out generalization, and we treat this as a proof of concept.

Table~\ref{table:cost} shows that one revision round consumes 24K tokens, 8.6 minutes, and \$0.274 per paper, corresponding to only 29\% of the tokens, 47\% of the wall-clock time, and 21\% of the API cost of a full run. The contract diff triggers selective regeneration while reusing unaffected assets, with most revision time spent on TTS and alignment. Thus, revision cost scales with diff size rather than deck length, enabling efficient and auditable refinement.
\section{Conclusion}
We presented \textbf{PaperContract}, which reformulates paper-to-video generation and revision as operations over a persistent contract state rather than repeated stage-wise reinterpretation. The contract preserves slide-level semantics, temporal records, and asset dependencies, providing shared references for multimodal realization and enabling localized edits through structural diffing and selective invalidation.

On the Paper2Video benchmark, PaperContract improves the primary automatic metrics over the evaluated baselines. Localized revision requires only about 21--47\% of the cost of full regeneration. Evaluating held-out user instructions is left to future work. These results indicate that persistent contracts provide a practical basis for coordinated generation and efficient post-generation refinement.

\clearpage
\section{Acknowledgments}
This work is supported by the Zhongguancun Academy under
Grant XTS0052. We are grateful to the anonymous reviewers for their insightful comments and constructive suggestions, which have greatly improved the quality of this paper.

\bibstyle{aaai2027}
\bibliography{ref}

\end{document}